\documentclass[10pt,twocolumn,letterpaper]{article}

\usepackage[pagenumbers]{cvpr}

\usepackage{cuted}
\usepackage{tikz}
\usetikzlibrary{arrows.meta,positioning}
\usepackage{fontawesome5}
\usepackage{multirow}
\usepackage{algorithm}
\usepackage{algpseudocode}

\definecolor{cvprblue}{rgb}{0.21,0.49,0.74}
\usepackage[pagebackref,breaklinks,colorlinks,allcolors=cvprblue]{hyperref}

\hypersetup{
  pdftitle={Simulate, Critique, Refine: VLM-Guided Physical Property Estimation for 3D Assets},
  pdfauthor={Ruiping Chen, Wang Zhao, Quan Long, Ying Shan}
}

\title{Simulate, Critique, Refine:\\ VLM-Guided Physical Property Estimation for 3D Assets}

\author{%
  Ruiping Chen\textsuperscript{1}\qquad
  Wang Zhao\textsuperscript{2}\qquad
  Quan Long\textsuperscript{1}\qquad
  Ying Shan\textsuperscript{2}\\[4pt]
  {\normalsize \textsuperscript{1}The Hong Kong University of Science and Technology}\\
  {\normalsize \textsuperscript{2}Tencent ARC Lab}%
}

\begin{document}
\maketitle
\begingroup
\newcommand{\probelabel}[1]{\parbox[c]{21mm}{\raggedright #1}}
\newcommand{\probetime}[1]{\makebox[\dimexpr\linewidth/6\relax]{#1\,s}}
\newcommand{\probestrip}[7]{%
  \parbox[c]{\dimexpr\textwidth-23mm\relax}{%
    \offinterlineskip
    \hbox{\includegraphics[width=\linewidth]{figures/duck_sequence_#1.jpg}}%
    \vskip0.6mm
    \hbox{\footnotesize
      \probetime{#2}\probetime{#3}\probetime{#4}%
      \probetime{#5}\probetime{#6}\probetime{#7}}%
  }%
}
\begin{strip}
  \centering
  \begin{tabular}{@{}l@{\hspace{2mm}}l@{}}
    \probelabel{\textbf{Free fall}} &
    \probestrip{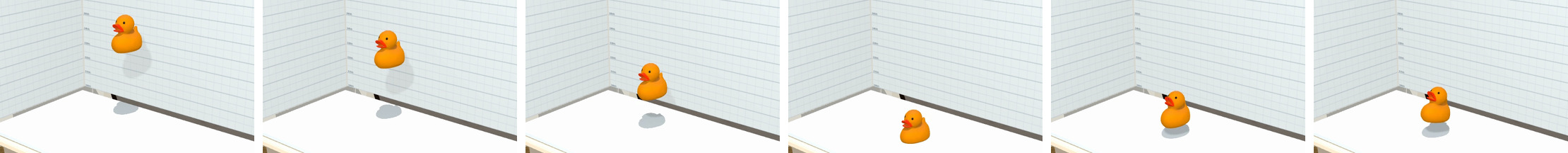}{0.03}{0.13}{0.23}{0.33}{0.43}{0.53} \\ \noalign{\vskip1.2mm}
    \probelabel{\textbf{Compression}} &
    \probestrip{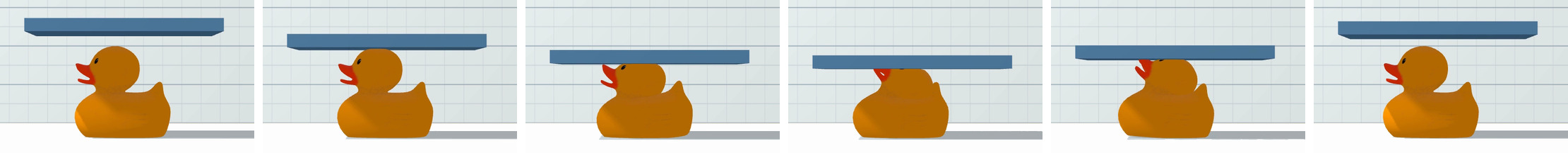}{0.60}{1.20}{1.80}{2.40}{3.00}{3.60} \\ \noalign{\vskip1.2mm}
    \probelabel{\textbf{Collision}} &
    \probestrip{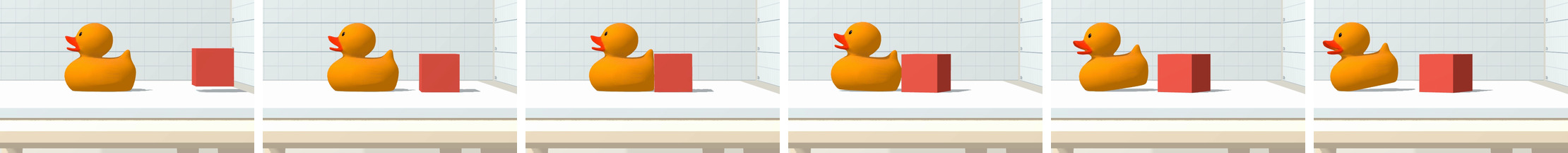}{0.00}{0.07}{0.13}{0.20}{0.27}{0.33} \\ \noalign{\vskip1.2mm}
    \probelabel{\textbf{Incline}\par\footnotesize $20^\circ$} &
    \probestrip{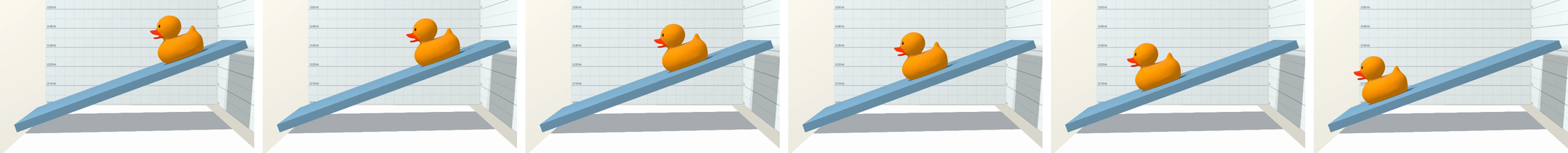}{0.00}{0.20}{0.40}{0.60}{0.80}{1.00}
  \end{tabular}
  \captionsetup{hypcap=false}
  \captionof{figure}{\textbf{Physical probe sequences for the same 3D asset.}
    With VLM-proposed parameters, the duck falls and rebounds, deforms under a plate, is struck by a block, and slides down an incline.
    The VLM uses these simulation videos to refine its parameter estimates.}
  \label{fig:probe-sequences}
  \captionsetup{hypcap=true}
\end{strip}
\endgroup

\begin{abstract}
Assigning plausible physical properties to 3D assets is essential for realistic simulation.
Vision-language models (VLMs) can estimate material properties from appearance, but their one-shot predictions often lack physical grounding.
We propose Simulate, Critique, Refine, a framework that uses simulation videos to refine physical property estimates.
A VLM predicts the initial parameters and selects a physical probe, such as free fall, compression, or collision.
It then reviews the resulting videos, revises the estimates under probe-specific update constraints, and selects the next probe.
On 113 SOPHY assets with fixed contact friction, refinement reduces mean annotation errors for Young's modulus, density, and Poisson's ratio by 17.4\%, 9.5\%, and 9.7\%, respectively, relative to the VLM's one-shot estimates.
Refinement also reduces errors from random initializations.
Eight rounds of text-only self-reflection improve none of the three mean errors.
\end{abstract}

\section{Introduction}
\label{sec:intro}

Recent advances in 3D reconstruction and generation have made realistic 3D assets increasingly accessible.
However, visual realism does not guarantee physical plausibility.
Properties such as density, Young's modulus, Poisson's ratio, and contact friction determine how objects move, deform, and interact with their surroundings.
Assigning these properties remains a challenge for building simulation-ready assets for robotics, embodied AI, and physics-based animation.

Vision-language models (VLMs) offer a promising approach to estimating physical properties from visual and semantic cues.
Yet recognizing an object's appearance is different from understanding how it should behave.
One-shot estimates may appear reasonable in isolation but produce implausible motion or deformation when used in simulation.
This raises a natural question: Can VLMs improve their physical property estimates by observing the behaviors those estimates produce?

We introduce \textbf{Simulate, Critique, Refine}, a simulation-in-the-loop framework that turns candidate physical parameters into observable behaviors.
Starting from an appearance-based estimate, a physics simulator subjects the asset to controlled probes, including free fall, compression, and collision.
A VLM then evaluates the resulting videos and proposes parameter updates and subsequent probes.
This iterative process allows the model to inspect the physical consequences of its predictions rather than relying solely on appearance or language-based reasoning.
To prevent unsupported updates, we discretize the parameter space and restrict revisions to properties relevant to each probe.

We evaluate our framework on 113 simulation-ready SOPHY assets~\cite{cao2026sophy}.
Compared with one-shot VLM predictions, refinement reduces mean annotation errors for Young's modulus, density, and Poisson's ratio by 17.4\%, 9.5\%, and 9.7\%, respectively.
Additional experiments show improvements from random initializations and demonstrate the benefits of probe-specific update restrictions.
In contrast, repeated text-only reflection does not achieve comparable gains.

Our contributions are threefold:
\begin{itemize}
  \item A \textbf{simulation-in-the-loop framework} for refining VLM-based physical property estimates through simulated behavioral feedback.
  \item A \textbf{probe-specific refinement strategy} that constrains parameter updates according to the physical interactions observed.
  \item An \textbf{empirical evaluation} demonstrating improvements over one-shot estimation and analyzing initialization, feedback, and refinement constraints.
\end{itemize}

\section{Related work}
\label{sec:related}

\subsection{Physical Property Estimation for 3D Assets}
\label{sec:related-assets}

Estimating a physical constant from images is an old problem, and the successful cases are the ones in which the motion was chosen to be measurable.
Galileo couples a physics engine to a recognition model so that observed motion can select among physical hypotheses~\cite{wu2015galileo}.
Physics 101 pushes the same idea toward unlabeled video of simple objects~\cite{wu2016physics101}.
Fabric video constrains stiffness and density~\cite{bouman2013fabric}, and visual vibrometry reads material properties from tiny oscillations~\cite{davis2015vibrometry}.
These methods recover a continuous parameter for a phenomenon that was filmed because the signal is there.

Once the input is a 3D asset rather than a filmed event, the estimate usually stops at appearance.
NeRF2Physics builds a language-embedded field and asks a language model for candidate materials, then reads density, friction, and hardness by zero-shot retrieval~\cite{zhai2024nerf2physics}.
Nothing in that pipeline is dropped, pressed, or slid.
PhysDreamer and Physics3D go one step further for generated dynamics: they optimize a material field so that a differentiable simulator of a 3D Gaussian matches a video a generative model invented~\cite{zhang2024physdreamer,liu2024physics3d}.
The target is a plausible animation, not a parameter that has to survive a second, different probe.

\subsection{Physics-based Simulation and Material Identification}
\label{sec:related-sim}

Differentiable simulators turn mass, friction, and elasticity into inputs of a computation graph.
DiffTaichi and gradSim backpropagate from a rendered or simulated observation into those inputs~\cite{hu2020difftaichi,jatavallabhula2021gradsim}.
PlasticineLab uses the same idea on soft bodies, with a differentiable material-point step as the model of the interaction~\cite{huang2021plasticinelab}.
PAC-NeRF uses differentiable simulation to estimate scene geometry and physical parameters from observed videos~\cite{li2023pacnerf}.
PhysGaussian integrates the material point method with 3D Gaussian splatting to animate scenes using manually specified material parameters~\cite{xie2024physgaussian}.

We use Genesis~\cite{genesis2024} for simulation and a frozen vision-language model for refinement.
The search is discrete, the step size is one bin, and an uninformative video is rejected instead of being turned into a loss.
Each probe is also tied to the parameters it can expose, so a compression that never touches the body is not allowed to edit Young's modulus.

\subsection{VLM}
\label{sec:related-vlm}

Vision-language models already answer questions about physical events, and the questions are usually recognition or prediction rather than identification.
CLEVRER asks a model to describe, explain, and counterfactually edit collisions among simple shapes~\cite{yi2020clevrer}.
Physion compares human and model predictions of whether two cued objects will come into contact as a scene unfolds~\cite{bear2021physion}.
Both benchmarks score an answer about a video that was generated under known physics.
They do not ask the model to name the constant that should be changed, or to refuse when the video never showed the event.

Later evaluations make the gap explicit.
PhysBench finds that models which are strong on commonsense visual questions are weak on mass, stiffness, friction, and dynamics~\cite{chow2025physbench}.
VideoPhy asks whether a generated video obeys the physics implied by its caption, and current generators often fail that check~\cite{bansal2025videophy}.
The critic uses the same structured interface across VLMs.
Our method does not ask the critic for a Pascal value or a free-form explanation from which to extract one.
The legal output is a verdict, a direction on at most two named bins, and either another probe or a stop.
If the probe was insufficient, the directions are ignored.

\section{Method}
\label{sec:method}

\subsection{Problem formulation}
\label{sec:bins}

Let $\mathcal{A}$ denote the input 3D asset, including its mesh and texture, and let $I$ denote the rendered stills supplied to the vision-language model (VLM). We estimate one physical parameter vector for the simulated body,
\begin{equation}
\boldsymbol{\theta} = (\rho, E, \nu, \mu),
\label{eq:theta}
\end{equation}
where $\rho$ is mass density in $\mathrm{kg/m^3}$, $E$ is Young's modulus in pascals, $\nu$ is the dimensionless Poisson's ratio, and $\mu$ is the dimensionless Coulomb friction coefficient at the body--support interface. We assume spatially uniform body properties and one friction coefficient for that interface.

\begin{figure*}[t]
  \centering
  \definecolor{flowsand}{HTML}{FBF3D5}
  \definecolor{flowsandedge}{HTML}{B8893A}
  \definecolor{flowsage}{HTML}{E3F1D8}
  \definecolor{flowsageedge}{HTML}{5E8F4A}
  \definecolor{flowblue}{HTML}{D7E7F8}
  \definecolor{flowblueedge}{HTML}{3D74B0}
  \definecolor{flowlilac}{HTML}{F3E3F4}
  \definecolor{flowlilacedge}{HTML}{9A5A98}
  \newcommand{\flowrow}[2]{%
    \makebox[10.5mm][l]{\fontsize{5.8}{6.4}\selectfont #2}%
    \raisebox{-.5\height}{\includegraphics[width=38mm]{figures/duck_flow_#1.jpg}}%
  }
  \newcommand{\flowtime}[1]{\makebox[9.5mm][c]{#1}}
  \begin{tikzpicture}[
      font=\small,
      base/.style={
        draw, rounded corners=3pt, align=center,
        inner xsep=1.5mm, inner ysep=1.2mm,
        line width=0.7pt
      },
      input/.style={base, fill=flowsand, draw=flowsandedge},
      state/.style={base, fill=flowsage, draw=flowsageedge},
      simbox/.style={base, fill=flowblue, draw=flowblueedge},
      judge/.style={base, fill=flowlilac, draw=flowlilacedge},
      model/.style={draw=flowblueedge, rounded corners=2pt, fill=flowblue!28!white,
        align=center, inner xsep=0.9mm, outer sep=0.35mm, inner ysep=1mm,
        font=\fontsize{6.6}{7.2}\selectfont, line width=0.65pt},
      arr/.style={-{Stealth[length=1.7mm]}, line width=0.85pt, draw=black!70},
      back/.style={arr, draw=flowsageedge}
    ]
    \node[input, minimum height=26mm, text width=40mm] (still) at (0,0) {%
      \textbf{Stills}\\[1.2mm]
      \includegraphics[width=40mm]{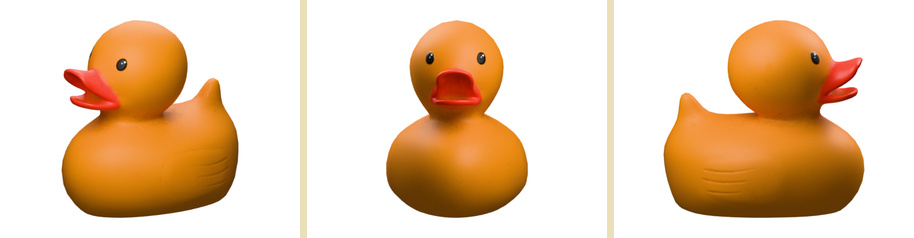}\\[0.8mm]
      {\scriptsize\mdseries Multi-view Appearance Renders}};
    \node[state, minimum height=26mm, text width=37mm] (prior) at (6.2,0) {%
      \textbf{VLM Prior}\\[1.2mm]
      {\scriptsize\fontencoding{T1}\ttfamily\selectfont
        \textquotedbl Its glossy yellow body\\
        suggests soft rubber.\textquotedbl\\[0.8mm]
        \textquotedbl E=1e5 Pa, mu=0.30\\
        nu=0.30, rho=950 kg/m3\\
        Start with free fall.\textquotedbl}};
    \node[simbox, minimum height=26mm, text width=49mm] (sim) at (11.9,0) {%
      \textbf{Simulator}\\[0.9mm]
      \includegraphics[height=11mm]{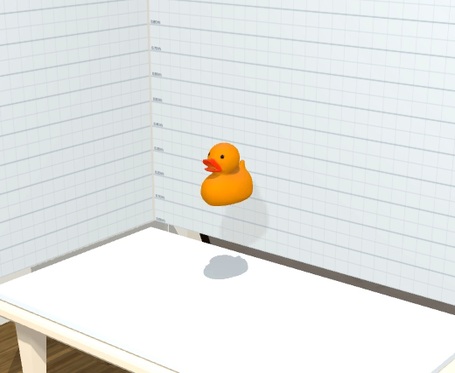}\\[0.7mm]
      {\scriptsize $E=10^5\,\mathrm{Pa},\quad\mu=0.30$\\
      $\rho=950\,\mathrm{kg/m^3},\quad\nu=0.30$}};
    \node[simbox, text width=49mm, minimum height=36mm] (vid) at (11.9,-3.85) {%
      \textbf{Videos from Three Viewpoints}\\[0.8mm]
      \flowrow{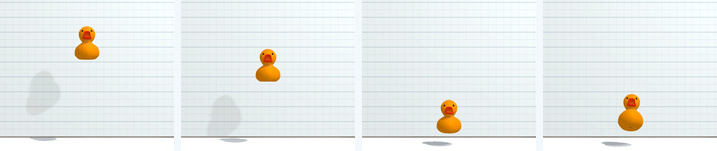}{Front}\\[0.45mm]
      \flowrow{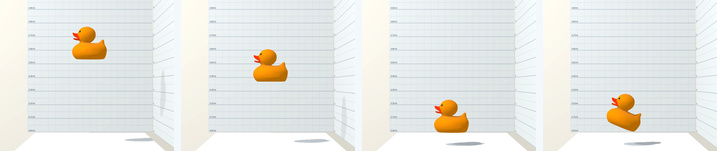}{Side}\\[0.45mm]
      \flowrow{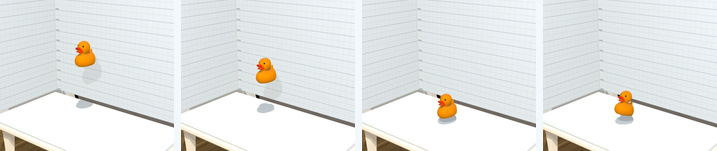}{Perspective}\\[0.65mm]
      {\fontsize{5.8}{6.4}\selectfont
      \makebox[10.5mm][l]{Time (s)}%
      \flowtime{0.03}\flowtime{0.17}\flowtime{0.30}\flowtime{0.57}}};
    \node[judge, minimum height=26mm, text width=36mm] (critic) at (5.4,-3.85) {%
      \textbf{\faIcon[solid]{eye}\ Critique}\\[1.2mm]
      {\scriptsize\fontencoding{T1}\ttfamily\selectfont
        \textquotedbl update=true\\
        E=up, others=stay\\
        next probe=compression\textquotedbl}};
    \node[state, minimum height=26mm, text width=40mm] (theta) at (0,-3.85) {%
      \textbf{\faIcon[solid]{check}\ Update}\\[1.2mm]
      {\footnotesize
        $E: 10^5 \to 10^{6}\,\mathrm{Pa}$\\
        $\nu=0.30,\quad\mu=0.30$\\
        $\rho=950\,\mathrm{kg/m^3}$}};
    \path (still.east) -- node[model, midway] (initmodel)
      {\textcolor{flowblueedge}{\faIcon[regular]{snowflake}}\\[0.3mm]Vision-\\Language\\Model} (prior.west);
    \path (vid.west) -- node[model, midway] (critmodel)
      {\textcolor{flowblueedge}{\faIcon[regular]{snowflake}}\\[0.3mm]Vision-\\Language\\Model} (critic.east);
    \draw[arr] (still.east) -- (initmodel.west);
    \draw[arr] (initmodel.east) -- (prior.west);
    \draw[arr] (prior.east) -- (sim.west);
    \draw[arr] (sim.south) -- (vid.north);
    \draw[arr] (vid.west) -- (critmodel.east);
    \draw[arr] (critmodel.west) -- (critic.east);
    \draw[arr] (critic.west) -- (theta.east);
    \draw[back] (theta.south) |- ([yshift=-3.2mm]vid.south) -| ([xshift=3.3mm]sim.east) -- (sim.east);
    \node[font=\footnotesize, text=flowsageedge, inner sep=1.5pt, fill=white]
      at (5.4,-5.97) {\faIcon[solid]{redo}\ next iteration};
  \end{tikzpicture}
  \caption{Framework overview. A frozen vision-language model proposes a prior from several appearance renders. The simulator runs a probe with the proposed parameters, and a frozen VLM critiques the synchronized front, side, and perspective videos. The duck frames illustrate the camera views. The illustrated update raises $E$ and keeps the other coordinates fixed.}
  \label{fig:loop}
\end{figure*}

The loop in Fig.~\ref{fig:loop} starts with one call to the appearance VLM $\mathcal{V}_{\mathrm{init}}$.
\begin{equation}
\bigl(\boldsymbol{\theta}^{(0)}, a^{(0)}\bigr)
  = \mathcal{V}_{\mathrm{init}}(I).
\label{eq:init}
\end{equation}
The superscript $(t)$ is a round index. Round $t=0$ begins with the appearance estimate $\boldsymbol{\theta}^{(0)}$ and first probe $a^{(0)}$. At round $t$, the simulator $\mathcal{S}$ runs the selected probe $a^{(t)}$ with the current estimate $\boldsymbol{\theta}^{(t)}$ and produces synchronized videos $\mathbf{y}^{(t)}$.
\begin{equation}
\mathbf{y}^{(t)} = \mathcal{S}\!\left(\mathcal{A}, \boldsymbol{\theta}^{(t)}, a^{(t)}\right).
\label{eq:sim}
\end{equation}
The critic reviews the videos in the context of the appearance stills, the current estimate, and the probe. We write $\mathcal{V}_{\mathrm{refine}}$ for the critic and the subsequent conversion of its decisions into legal slot changes, with this context implicit.
\begin{align}
\bigl(\Delta\boldsymbol{\theta}^{(t+1)}, a^{(t+1)}\bigr)
  &= \mathcal{V}_{\mathrm{refine}}\!\left(\mathbf{y}^{(t)}\right),
  \label{eq:critique}\\
\boldsymbol{\theta}^{(t+1)} &=
  \boldsymbol{\theta}^{(t)} + \Delta\boldsymbol{\theta}^{(t+1)}.
  \label{eq:refine}
\end{align}
Here $\Delta\boldsymbol{\theta}^{(t+1)}$ is the change in physical parameter values from round $t$ to round $t+1$, with zero entries for coordinates that stay in their current slots. The symbol $a^{(t+1)}$ selects the next probe or signals \texttt{done}.

\subsection{Initial estimate from appearance}
\label{sec:vlm}

The appearance VLM uses textured stills from multiple viewpoints. It returns an initial probe, one slot per predicted coordinate, and a short rationale. We choose sparse slots at the resolution needed to distinguish deformation, rebound, or stopping distance in the rendered probes. Finer changes can produce nearly identical videos for both human viewers and VLMs.

\subsection{Probing and simulation}
\label{sec:probes}

\begin{figure*}[t]
  \centering
  \newcommand{\sceneview}[2]{%
    \begin{minipage}[t]{0.326\textwidth}
      \centering
      \includegraphics[width=\linewidth,trim=0bp 45bp 0bp 60bp,clip]{figures/probe_scene_#1.jpg}\\[-1pt]
      \small #2
    \end{minipage}}
  \sceneview{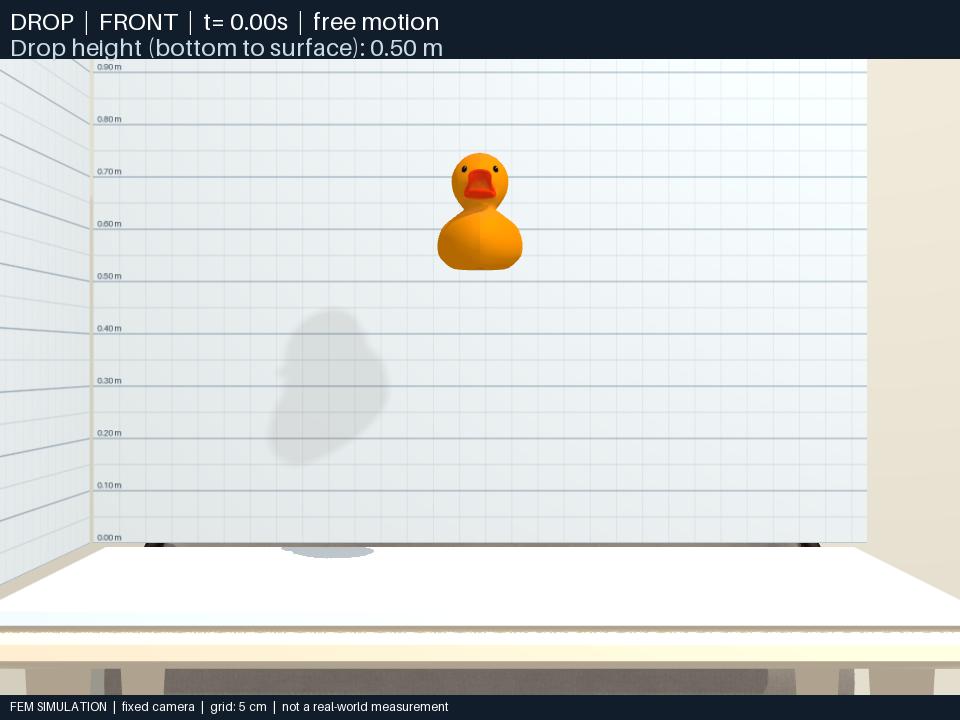}{(a) Front}\hfill
  \sceneview{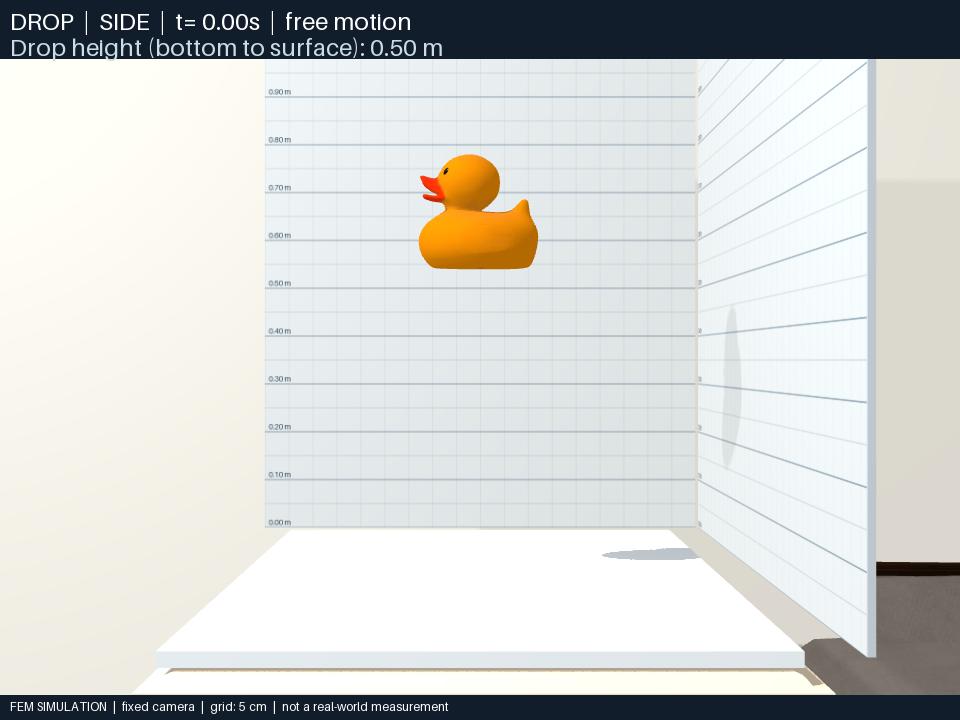}{(b) Side}\hfill
  \sceneview{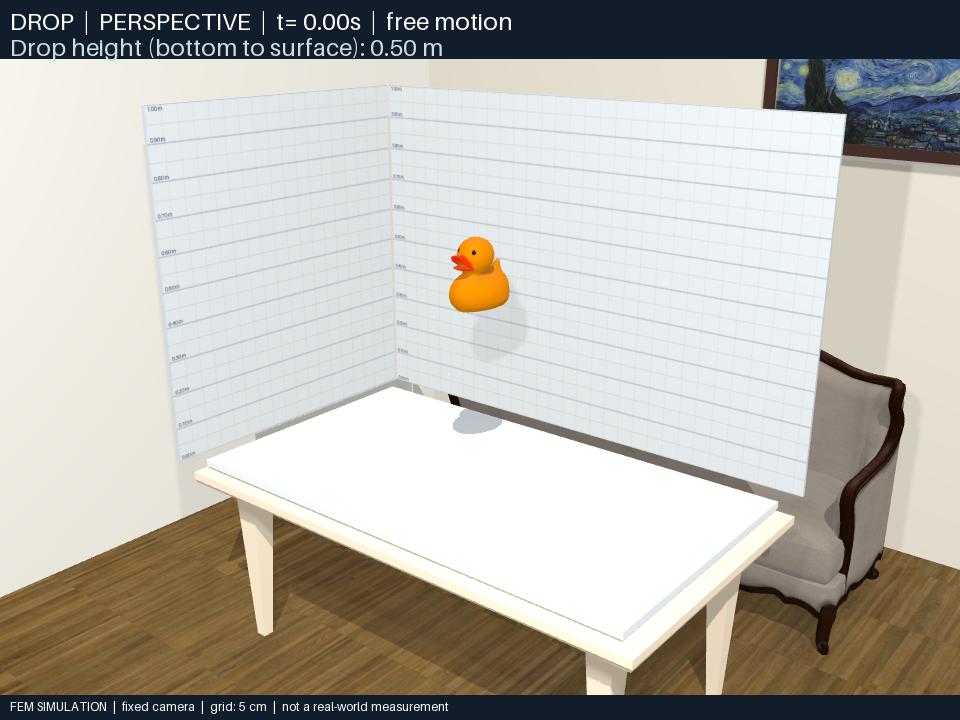}{(c) Perspective}
  \caption{Probe scene at the start of a rubber duck free-fall example. The synchronized views show the test asset, the support table, and the gridded backdrop. The perspective view shows their arrangement, while the front and side views make vertical and lateral motion easier to inspect.}
  \label{fig:probe-scene}
\end{figure*}

We simulate the asset under a selected probe and record synchronized front, side, and perspective views (Fig.~\ref{fig:probe-scene}). In the SOPHY experiments, Genesis~\cite{genesis2024} models deformation with finite elements and resolves contact with Incremental Potential Contact (IPC). We simulate the largest closed mesh component that passes geometry checks. The illustrative duck probes use the implicit finite-element solver with Genesis's default contact handling. The mesh, scale, camera poses, and probe definitions stay fixed during refinement.

Figure~\ref{fig:probe-sequences} shows motion sequences for free fall, compression, collision, and incline probes. Table~\ref{tab:probes} links each probe to the properties its motion can inform. Landing deformation gives coarse evidence about stiffness and density. Collision reveals deformation and inertial response under impact, and compression reveals flattening and lateral bulge. Slide, incline, and spin-down provide friction cues through stopping distance, slip onset, and angular slowdown.

\begin{table}[t]
  \centering
  \caption{Probes and the properties they can inform. SOPHY provides annotations for $E$, $\rho$, and $\nu$. We hold $\mu$ fixed in that benchmark because it is unannotated.}
  \label{tab:probes}
  \small
  \setlength{\tabcolsep}{3.5pt}
  \begin{tabular}{llp{3.3cm}}
    \toprule
    Probe & Cues for & Observable event \\
    \midrule
    Free fall & $\rho$, coarse $E$ & The body lands. \\
    Incline & $\mu$ & The body rests on the ramp or slips. \\
    Slide & $\mu$ & The body slides and slows. \\
    Collision & $E$ & The block strikes the body. \\
    Compression & $E$, $\nu$ & The plate presses the body. \\
    Spin-down & $\mu$ & The body spins and slows. \\
    \bottomrule
  \end{tabular}
\end{table}

\subsection{Feedback and refinement}
\label{sec:refine}

The critic sees the current estimate and the three probe videos. It proposes whether to update, the direction for each coordinate, and a next probe or a stop. Eligible coordinates move at most one slot per round, and an insufficient verdict preserves the current estimate. The loop continues until the critic stops or reaches the configured critique budget.

\section{Experiments}
\label{sec:experiments}
% Generated from the SOPHY experiment records.
\newcommand{\SophyMainN}{113}
\newcommand{\SophyMedianRounds}{4}
\newcommand{\SophyEndpointRows}{VLM one-shot (baseline) & 2.2429 & -- & 0.335 & -- & 0.0779 & -- \\
Adaptive video refinement (ours) & \textbf{1.8524} & $\downarrow17.4$ & \textbf{0.303} & $\downarrow9.5$ & \textbf{0.0704} & $\downarrow9.7$ \\
CLIP + material table (continuous) & 2.1049 & $\downarrow6.2$ & 0.401 & $\uparrow19.8$ & 0.0827 & $\uparrow6.2$ \\
CLIP + material table (shared bins) & 2.1201 & $\downarrow5.5$ & 0.383 & $\uparrow14.6$ & 0.0724 & $\downarrow7.0$ \\
\midrule
Closest allowed slot (oracle) & 0.1398 & -- & 0.025 & -- & 0.0011 & -- \\}
\newcommand{\SophyChangeRows}{$E$ & $-0.3905$ & $[-0.5503,\,-0.2291]$ \\
$\rho$ & $-0.032$ & $[-0.051,\,-0.016]$ \\
$\nu$ & $-0.0075$ & $[-0.0113,\,-0.0035]$ \\}
\newcommand{\SophyAblationRows}{Standard bins & \SophyBeforeAfter{2.243}{\textbf{1.852}} & $\downarrow17.4$ & \SophyBeforeAfter{0.335}{0.303} & $\downarrow9.5$ & \SophyBeforeAfter{0.0779}{0.0704} & $\downarrow9.7$ \\
Coarse bins & \SophyBeforeAfter{2.390}{1.983} & $\downarrow17.0$ & \SophyBeforeAfter{0.356}{\textbf{0.299}} & $\downarrow15.9$ & \SophyBeforeAfter{0.0732}{0.0633} & $\downarrow13.5$ \\
Fine bins & \SophyBeforeAfter{2.461}{2.262} & $\downarrow8.1$ & \SophyBeforeAfter{0.338}{0.317} & $\downarrow6.4$ & \SophyBeforeAfter{0.0598}{\textbf{0.0592}} & $\downarrow1.1$ \\
Random prior & \SophyBeforeAfter{2.598}{2.015} & $\downarrow22.5$ & \SophyBeforeAfter{0.407}{0.344} & $\downarrow15.5$ & \SophyBeforeAfter{0.0781}{0.0734} & $\downarrow6.0$ \\
Text reflection (baseline) & \SophyBeforeAfter{2.229}{2.264} & $\uparrow1.6$ & \SophyBeforeAfter{0.334}{0.334} & 0.0 & \SophyBeforeAfter{0.0779}{0.0779} & 0.0 \\}

% Dataset-wide counts from runs/sophy_pipeline_inventory/screening.jsonl.
\newcommand{\SophyInventoryN}{3,004}
\newcommand{\SophyInventoryPipeline}{185}
\newcommand{\SophyInventoryDominant}{569}
\newcommand{\SophyInventoryHomogeneous}{56}
\newcommand{\SophyInventoryMaterial}{579}
\newcommand{\SophyInventoryIntersection}{113}

\begin{table*}[t]
  \centering
  \caption{Mean annotation errors on the same \SophyMainN{} SOPHY objects. Arrows show relative percentage changes from VLM one-shot. Bold marks the lowest prediction error per property. The oracle uses the reference to find the closest allowed bin.}
  \label{tab:main}
  \small
  \begin{tabular}{lrr@{\hspace{14pt}}rr@{\hspace{14pt}}rr}
    \toprule
    Estimate & $\bar e_E$ & $\Delta$ (\%) & $\bar e_\rho$ & $\Delta$ (\%) & $\bar e_\nu$ & $\Delta$ (\%) \\
    \midrule
    \SophyEndpointRows
    \bottomrule
  \end{tabular}
\end{table*}

\begin{figure*}[t]
  \centering
  \includegraphics[width=\textwidth]{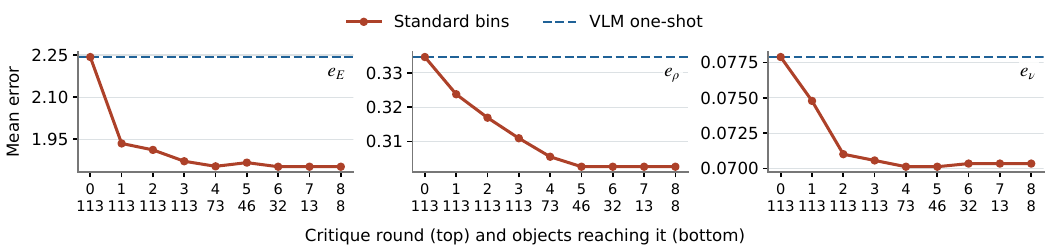}
  \caption{\textbf{Standard-bin refinement on the \SophyMainN{} selected SOPHY objects.}
  The horizontal line in each panel marks the VLM one-shot error at round zero (Table~\ref{tab:main}).
  The refinement curve carries the last estimate forward after early stopping. Counts below the round index show how many objects reached that round.}
  \label{fig:convergence}
\end{figure*}

\subsection{Experimental setup}
\label{sec:setup}

High-quality textured meshes with watertight simulation geometry and expert-reviewed physical annotations are scarce. Some datasets obtain physical labels from VLM predictions alone~\cite{lv2026physgm}. We exclude unverified one-shot VLM labels as reference targets because they would reward agreement with another appearance-based estimate. We use SOPHY as our evaluation reference because experts iteratively review its VLM-proposed material values~\cite{cao2026sophy}. We screen its meshes for simulation readiness and require either a dominant part or homogeneous material parameters (Table~\ref{tab:sophy-inventory}), retaining \SophyMainN{} assets.

We use the frozen Qwen3.6-27B-FP8 vision-language model for initialization and refinement, served through vLLM. From appearance renders, Qwen proposes the initial parameters and the first probe. At each video critique, it uses the appearance stills and three synchronized views of the Genesis simulation with IPC to propose parameter updates and select the next probe. Adaptive runs can stop within an eight-critique budget. A probe mask limits updates to $E$ and $\rho$ after free fall, $E$ and $\nu$ after compression, and $E$ after collision. The remaining probes leave these parameters unchanged. Since SOPHY lacks contact friction annotations, we mask $\mu$ for every probe, hold it at $0.30$, and score $E$, $\rho$, and $\nu$ against the annotations.

For predictions $(\hat E,\hat\rho,\hat\nu)$ and annotations $(E^*,\rho^*,\nu^*)$, we measure
\begin{equation}
e_E = \left|\log_{10}\frac{\hat E}{E^*}\right|,
\quad e_\rho = \left|\log_{10}\frac{\hat\rho}{\rho^*}\right|,
\quad e_\nu = \left|\hat\nu - \nu^*\right|.
\label{eq:err}
\end{equation}
Because $E$ and $\rho$ span orders of magnitude, we use absolute log ratios so that a given multiplicative deviation has the same error at every scale. We use absolute differences for the bounded $\nu$. We average over objects and bootstrap paired final-minus-initial differences with 5,000 draws.

\begin{table}[t]
  \centering
  \caption{Eligibility screening across all \SophyInventoryN{} SOPHY assets. A pipeline pass requires valid inputs, a 48-step free-fall simulation in Genesis with IPC, and encoded video from all three views. Homogeneity requires identical annotated $E$, $\rho$, and $\nu$ across occupied parts.}
  \label{tab:sophy-inventory}
  \small
  \begin{tabular}{@{}lr@{}}
    \toprule
    Criterion & Objects \\
    \midrule
    Passes the simulation pipeline & \SophyInventoryPipeline \\
    Dominant annotated part $\geq80\%$ by volume & \SophyInventoryDominant \\
    Homogeneous physical parameters & \SophyInventoryHomogeneous \\
    Dominant part $\geq80\%$ or homogeneous & \SophyInventoryMaterial \\
    Passes pipeline and meets either material criterion & \SophyInventoryIntersection \\
    \bottomrule
  \end{tabular}
\end{table}

\begin{table}[t]
  \centering
  \caption{Paired differences in final minus one-shot error on SOPHY. Entirely negative 95\% bootstrap intervals support a reduction in mean error for each property.}
  \label{tab:sophy-deltas}
  \small
  \setlength{\tabcolsep}{3.4pt}
  \begin{tabular}{lcc}
    \toprule
    Parameter & Mean change & 95\% CI \\
    \midrule
    \SophyChangeRows
    \bottomrule
  \end{tabular}
\end{table}

\subsection{Main experiment on SOPHY}
\label{sec:main-comparison}

With standard bins, the median number of video critiques per object was \SophyMedianRounds{} (Fig.~\ref{fig:convergence}). The paired intervals lie below zero for all three properties, providing statistical evidence that refinement reduces mean error relative to the model's one-shot predictions on SOPHY (Table~\ref{tab:sophy-deltas}).

\paragraph{Static baselines.}
The VLM one-shot baseline is the stored round-zero estimate. CLIP ViT-B/32~\cite{radford2021clip} ranks 27 materials using mean cosine similarity across four renders. We take the top material's geometric midpoints for $E$ and $\rho$ and arithmetic midpoint for $\nu$~\cite{beveridge2025material}, with and without projection to the standard grid. Refinement has lower mean errors than both CLIP variants (Table~\ref{tab:main}).

\begin{table*}[t]
  \centering
  \caption{Initial and final mean errors on SOPHY. Standard bins use the same evaluation cohort as Table~\ref{tab:main}. The $\Delta$ columns show relative changes from each arm's initial error. Bold marks the lowest final error per property.}
  \label{tab:model-prior-bins}
  \small
  \newcommand{\SophyBeforeAfter}[2]{#1\,$\to$\,#2}
  \begin{tabular}{lrr@{\hspace{14pt}}rr@{\hspace{14pt}}rr}
    \toprule
    Condition & $\bar e_E$ & $\Delta$ (\%) & $\bar e_\rho$ & $\Delta$ (\%) & $\bar e_\nu$ & $\Delta$ (\%) \\
    \midrule
    \SophyAblationRows
    \bottomrule
  \end{tabular}
\end{table*}

\begin{figure*}[t]
  \centering
  \begin{subfigure}{\textwidth}
    \includegraphics[width=\linewidth]{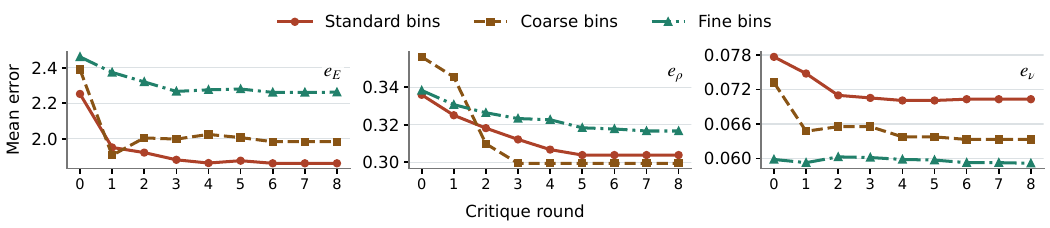}
    \caption{Standard, coarse, and fine bins.}
    \label{fig:bin-errors}
  \end{subfigure}\par\smallskip
  \begin{subfigure}{\textwidth}
    \includegraphics[width=\linewidth]{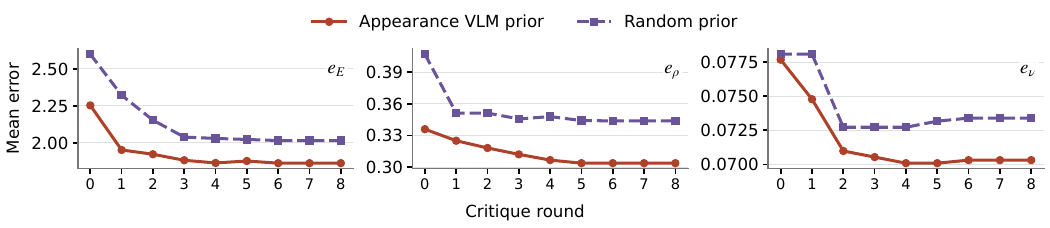}
    \caption{Appearance and random priors with standard bins.}
    \label{fig:random-errors}
  \end{subfigure}\par\smallskip
  \begin{subfigure}{\textwidth}
    \includegraphics[width=\linewidth]{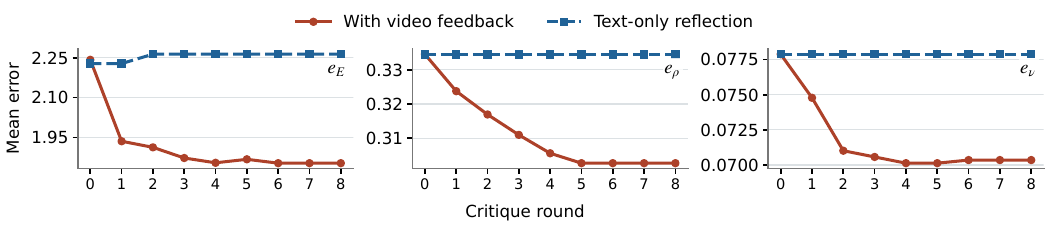}
    \caption{Simulation video feedback and text-only self-reflection with standard bins.}
    \label{fig:text-reflection}
  \end{subfigure}
  \caption{\textbf{SOPHY comparisons.} Each arm starts from its own prior. Curves carry the last estimate forward after early stopping.}
  \label{fig:sophy-ablations}
\end{figure*}

\begin{figure*}[t]
  \centering
  \includegraphics[width=\textwidth]{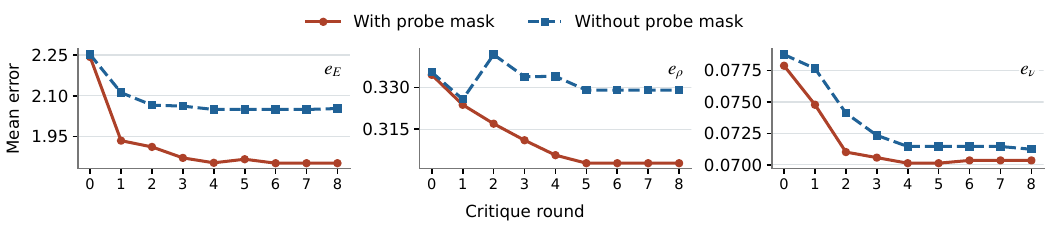}
  \caption{\textbf{Refinement with and without probe-specific update restrictions on SOPHY.} We carry the last estimate forward after early stopping.}
  \label{fig:probe-mask}
\end{figure*}

\begin{figure}[t]
  \centering
  \includegraphics[width=\columnwidth]{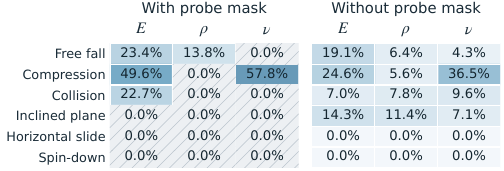}
  \caption{\textbf{Parameter updates by probe on SOPHY.}
  Cells show the share of critiques for that probe that changed each parameter's bin. The masked and unrestricted runs completed 511 and 603 critiques, respectively. Hatching marks blocked updates.}
  \label{fig:probe-update-heatmap}
\end{figure}

\subsection{Ablation Study}
\label{sec:controlled}

\subsubsection{Random Prior}
To assess the role of the appearance VLM at initialization, we replace its prior with independent uniform draws for $E$, $\rho$, and $\nu$ from their standard slots. This tests whether refinement can improve estimates without an appearance-based starting point. Mean errors decrease for all three properties from random starts. The appearance prior yields lower final errors for $E$, $\rho$, and $\nu$ (Fig.~\ref{fig:random-errors}).

\subsubsection{Video Feedback}
\label{sec:feedback-ablation}
To test the role of video feedback, we remove the simulator and let the VLM reflect in text on its appearance-based estimate for eight rounds. The critic uses the initial rationale and previous text reflections. Mean density and Poisson's ratio errors stay flat, and Young's modulus error rises slightly before leveling off. With simulation feedback, mean errors decrease for all three properties (Fig.~\ref{fig:text-reflection}, Table~\ref{tab:model-prior-bins}). Repeated text reflection alone does not reproduce the gains of simulation-based refinement.

\subsubsection{Probe-Specific Update Restrictions}
We remove the probe-specific update mask and its rules from the critic prompt. Both arms use standard bins and independent appearance priors. Unrestricted refinement yields higher final mean errors for all three properties (Fig.~\ref{fig:probe-mask}). Without the mask, collision and incline can update each property. Sliding and spin-down leave these estimates unchanged (Fig.~\ref{fig:probe-update-heatmap}).

\subsection{Bin Spacing}
To assess discretization, we vary the grid for initialization and updates. Coarse bins retain every second standard slot, including the endpoints. Fine bins add midpoints in log space for $E$ and $\rho$ and in linear space for $\nu$. Standard bins give the lowest final $E$ error, fine bins the lowest $\nu$ error, and coarse bins the lowest $\rho$ error. The paired interval for the coarse--standard density difference includes zero. SOPHY's integer annotations for $E$ and $\rho$ and few distinct values for $\nu$ limit the resolution of this comparison (Table~\ref{tab:model-prior-bins}, Fig.~\ref{fig:bin-errors}).

\section{Conclusion}
\label{sec:conclusion}

{\interlinepenalty=10000
We presented \textbf{Simulate, Critique, Refine}, a simulation-in-the-loop framework for iterative physical property estimation.
By evaluating the simulated consequences of candidate parameters, our method enables VLMs to refine appearance-based predictions through controlled physical probes.
Experiments on SOPHY demonstrate reduced annotation errors for Young's modulus, density, and Poisson's ratio, including improvements from random initializations.
Unlike text-only reflection, simulation-based refinement provides observable behavioral feedback for updating parameter estimates.
Our results highlight the potential of reasoning about physical properties through their observable behaviors.
\par}

\section*{LLM Usage Statement}
{\interlinepenalty=10000
We use Qwen3.6-27B-FP8 for physical parameter estimation and simulation critique. OpenAI Codex assisted with implementation, experiment execution, figure preparation, and manuscript editing. OpenAI ChatGPT was used for reviewer-style feedback and manuscript drafting and editing.
\par}

{
\small
\bibliographystyle{ieeenat_fullname}
\bibliography{refs}
}

\end{document}